\def\BRIMarxiv{}
\documentclass[letterpaper]{article} 
\ifdefined\BRIMarxiv
  \usepackage{cuted}
  \usepackage{needspace}
  \usepackage[preprint]{aaai2027}
\else
  \usepackage{aaai2027}
\fi

\usepackage[hyphens]{url} 
\usepackage{graphicx} 
\usepackage{natbib} 
\usepackage{caption} 
\usepackage{amsmath}
\usepackage{amssymb}
\usepackage{booktabs}
\usepackage{multirow}

\title{BRIM: Beyond Reference for Identity-Preserving Makeup Synthesis}
\author{
    Zonghui Li\textsuperscript{\rm 1,2},
    Yi Dong\textsuperscript{\rm 2}\protect\thanks{Corresponding authors.},
    Zhengxuan Wei\textsuperscript{\rm 3,2},
    Xianhui Lin\textsuperscript{\rm 2},
    Bo Wei\textsuperscript{\rm 4,2},\\
    Zhongzhong Li\textsuperscript{\rm 2},
    Xing Liu\textsuperscript{\rm 2},
    Hong Gu\textsuperscript{\rm 2},
    Xu Yang\textsuperscript{\rm 1}\protect\footnotemark[1]
}
\affiliations{
    \textsuperscript{\rm 1}Southeast University\\
    \textsuperscript{\rm 2}vivo BlueImage Lab, vivo Mobile Communication Co., Ltd., China\\
    \textsuperscript{\rm 3}Nanjing University\\
    \textsuperscript{\rm 4}Harbin Institute of Technology\\
    lzh26@seu.edu.cn, ydong@outlook.com, xuyang\_palm@seu.edu.cn
}

\begin{document}

\maketitle

\begin{abstract}
Makeup synthesis is an important task in digital portrait editing. While existing methods perform well in reference-guided makeup transfer, automatic portrait-editing systems may receive neither an explicit makeup reference nor a target style. In this setting, the system must generate a plausible makeup appearance directly from a bare-face portrait while preserving facial identity and non-target content. Facial attributes, outfit, and background provide portrait-level cues for synthesis. We formulate this setting as \emph{reference-free, portrait-conditioned makeup synthesis} and introduce \textbf{BRIM} (\textbf{B}eyond \textbf{R}eference for \textbf{I}dentity-Preserving \textbf{M}akeup Synthesis), a unified framework for this task.
BRIM addresses the task through three complementary designs. First, a two-stage inverse de-makeup curriculum alleviates scarce aligned supervision by constructing face-level pairs from real makeup targets and synthetic bare-face inputs. Second, an asymmetric architecture uses a vision-language model to encode the bare face, outfit, and background, while the generative backbone processes only the facial crop to retain fine-grained details. Finally, a token-wise mixture of LoRA experts provides spatially adaptive capacity for heterogeneous cosmetic edits.
Experiments show that BRIM achieves the strongest preservation of facial identity and non-facial content among the evaluated methods while maintaining competitive perceptual quality and makeup compatibility. User study further supports this balance, with BRIM receiving the highest overall user preference. The code and model weights will be released.
\end{abstract}
\section{Introduction}
\label{sec:intro}

\begin{figure}[t]
  \centering
  \includegraphics[width=\columnwidth]{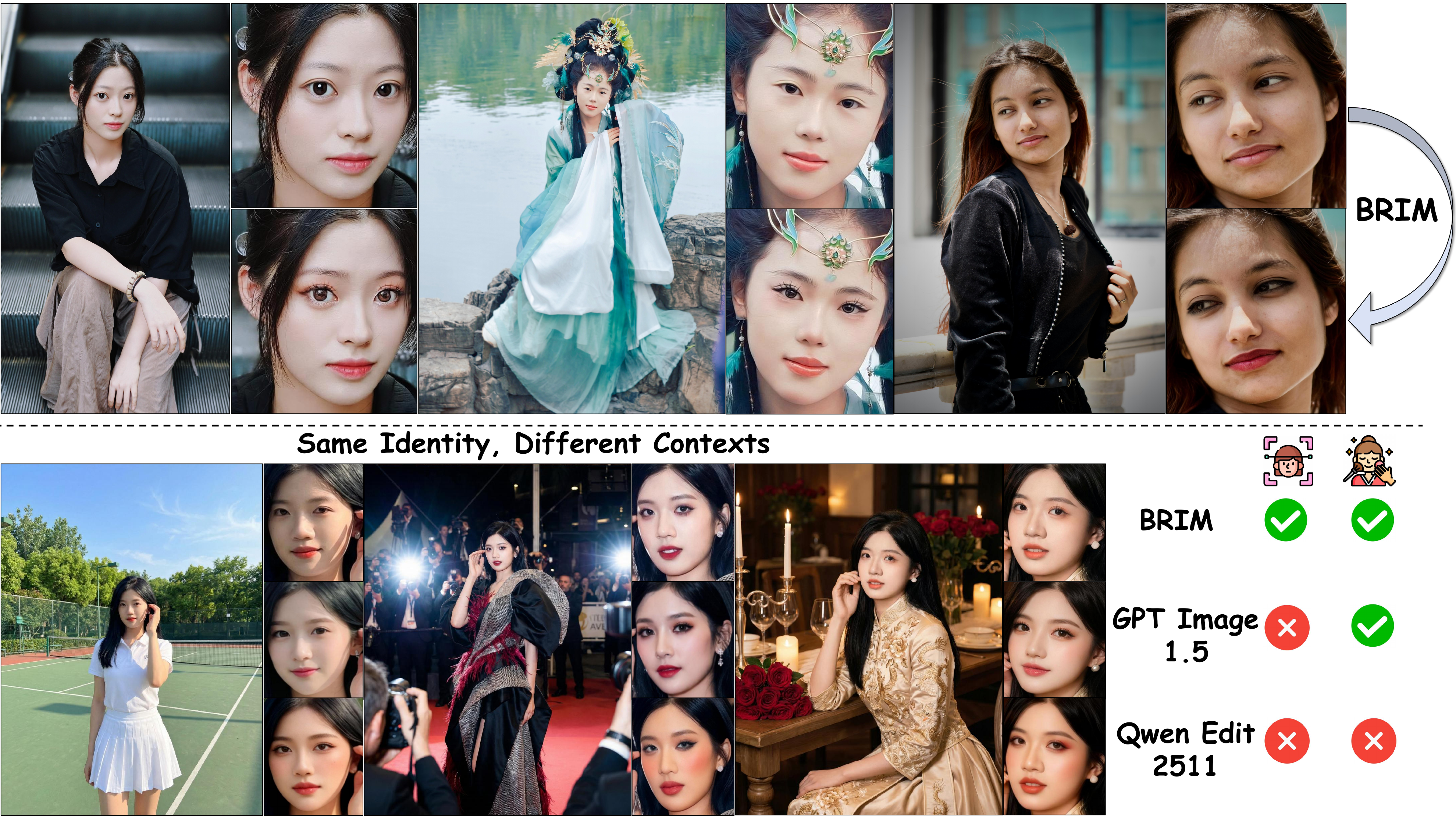}
  \caption{Reference-free makeup synthesis with BRIM.
  \textbf{Top:} Each example shows the source portrait, bare-face crop (upper), and BRIM result (lower), with no reference image or target style.
  \textbf{Bottom:} For the same identity in different portrait contexts, the crops show results from BRIM and baselines.
  BRIM produces varied makeup appearances across different contexts while better preserving facial identity.}
  \label{fig:teaser}

\end{figure}

Facial makeup is a common portrait edit in mobile beauty applications, enhancement pipelines~\cite{conde2023perceptual}, and augmented-reality cosmetic try-on~\cite{an2023arcosmetics}.
Academic research has predominantly formulated it as reference-guided transfer: given a bare source face and an explicit makeup reference or style control, the goal is to reproduce the specified appearance while preserving source identity~\cite{Li2018BeautyGAN,Jiang2020PSGAN,Li2022EleGANt,zhang2025stablemakeup,Zhu2025FLUXMakeup,park2026dreammakeup}.
This formulation enables precise customization but assumes that the desired appearance is known in advance.

A complementary practical setting remains less explored.
In automatic portrait editing, a user may wish to generate plausible makeup directly from a genuine bare-face portrait, without searching for a reference or specifying a target style.
Automatic makeup recommendation systems reduce manual reference selection but generally operate within structured attributes or predefined effect spaces~\cite{alashkar2017examples,nguyen2017smart}, whereas general-purpose image editors support open-ended generation but may alter identity-bearing structures or unrelated content.
This leaves a gap between controllable makeup-specific transfer and open-ended portrait editing: how can a system synthesize makeup beyond an explicit reference while retaining the identity fidelity expected of a face-editing method?

We address this gap through \emph{reference-free, portrait-conditioned makeup synthesis}.
Given a genuine bare-face portrait, the goal is to generate a plausible makeup appearance while preserving facial identity and non-target regions.
Facial attributes, outfit, and background serve as auxiliary cues rather than defining a unique target makeup.
Figure~\ref{fig:teaser} illustrates both aspects of this formulation.
The upper panel shows reference-free results across diverse portraits, while the lower panel fixes identity and varies the surrounding context.
In these examples, BRIM produces distinct makeup appearances across contexts while preserving identity more consistently than the shown general-purpose editors, illustrating that context modulates rather than uniquely determines the output.

Achieving this goal presents three technical challenges.
\textbf{First, spatially aligned training supervision is scarce.}
Capturing matched bare--makeup pairs is difficult at scale~\cite{Li2018BeautyGAN,Sun2024CSDMT,jin2024toward}, while synthetic targets may inherit identity shifts or artifacts~\cite{BeautyGANPlus2022PMT,lu2025beautybank,Yang2025FFHQMakeup}.
\textbf{Second, portrait-level conditioning competes with facial detail preservation.}
Under the fixed input resolution of a generative backbone~\cite{peebles2023scalabledit,rombach2022highldm}, processing the entire portrait reduces the effective spatial resolution allocated to the face, whereas discarding the surrounding portrait removes potentially useful auxiliary cues.
\textbf{Third, makeup synthesis involves spatially heterogeneous edits.}
Cosmetic changes differ across facial regions while identity-bearing geometry and skin details must remain stable; a single LoRA~\cite{hu2022lora} uses the same low-rank adaptation across visual tokens, potentially limiting its flexibility.

We address these challenges with \textbf{BRIM}, a unified framework for reference-free makeup synthesis.
\textbf{(1) Inverse De-makeup Data Construction.}
We derive aligned synthetic bare-face proxies from real makeup portraits through a two-stage inverse de-makeup curriculum, retaining real makeup appearances as training targets.
\textbf{(2) Portrait-Conditioned, Face-Specific Synthesis.}
A Vision-Language Model (VLM) encodes the face, outfit, and background, while the generative Variational Auto-Encoder (VAE)~\cite{kingma2013autovae} processes only a high-resolution facial crop, preserving portrait cues without sacrificing facial detail.
\textbf{(3) Dynamic Routing via Mixture of LoRA Experts.}
We integrate a token-wise Mixture of LoRA Experts (MoLE)~\cite{wu2024mole}, allowing visual tokens to use specialized low-rank updates for spatially varying cosmetic patterns.

Experiments on curated portraits with genuine bare faces show that BRIM achieves the strongest identity and non-face preservation among the evaluated methods while maintaining competitive perceptual and makeup-compatibility results.
A blinded user study further shows the highest overall preference for BRIM, supporting its balance between localized makeup generation and identity fidelity.

In summary, our main contributions are as follows:
\begin{itemize}
    \item \textbf{Reference-Free, Portrait-Conditioned Makeup Synthesis:}
    We generate makeup directly from a genuine bare-face portrait without a reference or target style, using portrait context as an auxiliary cue while preserving identity and non-target regions.
    \item \textbf{Inverse De-makeup Data Construction:}
    A two-stage curriculum derives aligned synthetic bare-face proxies from real makeup portraits, providing identity-consistent supervision with real makeup targets.
    \item \textbf{Face-Specific BRIM Architecture:}
    Portrait-level conditioning, face-specific generation, and token-wise MoLE adaptation provide a favorable balance between identity preservation, localized editing, and makeup quality.
\end{itemize}

\section{Related Work}
\subsection{Facial Makeup Synthesis}
Most makeup methods formulate the task as reference-guided transfer, applying the appearance of a reference face to a bare source while preserving identity.
Early deep learning approaches employed localized networks or Generative Adversarial Networks (GANs), including DLMTN~\cite{Liu2016DLMTN}, BeautyGAN~\cite{Li2018BeautyGAN}, and PairedCycleGAN~\cite{Chang2018PairedCycleGAN}.
Subsequent studies improved transfer under pose and expression variations through region-aware modeling~\cite{Gu2019LADN,Jiang2020PSGAN,Deng2021SISCodes,Xiang2022RamGAN}, semantic correspondence~\cite{Sun2022SSAT}, and latent style disentanglement~\cite{Chen2019BeautyGlow,Li2022EleGANt}.
Further advances enhanced robustness to in-the-wild makeup patterns and the preservation of facial details~\cite{Nguyen2021LipstickAintEnough,Liu2021PSGANpp,Yan2023BeautyREC}.
More recently, diffusion-based approaches have achieved improved realism and controllability through stronger generative priors~\cite{zhang2025stablemakeup,sun2024shmt,ruan2025mad,Zhu2025FLUXMakeup,wu2025evomakeup,park2026dreammakeup}.
Adjacent directions include identity-preserving single-image face editing, 3D avatar makeup transfer, and joint makeup transfer and steganography~\cite{khan2026instaface,zhong2026avatarmakeup,yang2026jointmakeupsteg}.
Despite these advances, makeup synthesis still predominantly assumes an explicit reference or user-provided style control.

A separate line studies automatic makeup recommendation, inferring attributes from facial traits, expert knowledge, or predefined rules and rendering them through structured or component-wise effects~\cite{alashkar2017examples,nguyen2017smart}.
Such systems reduce manual reference selection but remain restricted to predefined effect spaces.
In contrast, we study reference-free makeup synthesis, which generates makeup directly from a bare-face portrait without a reference image or user-specified makeup style.
Facial attributes, outfit, and background serve as auxiliary cues for synthesis, while preserving facial identity and non-target regions remains a core requirement.

\subsection{Paired Data Construction for Facial Makeup}
A fundamental bottleneck in training high-fidelity makeup synthesis models is the scarcity of spatially aligned bare--makeup image pairs.
Capturing a person before and after makeup under identical pose, expression, illumination, and imaging conditions is difficult at scale.
Consequently, early methods commonly relied on unpaired makeup collections, such as the MT and BeautyFace datasets~\cite{Li2018BeautyGAN,Yan2023BeautyREC}, or adopted weakly supervised and unsupervised objectives~\cite{Sun2024CSDMT,jin2024toward}.
However, the absence of aligned supervision makes it difficult to separate cosmetic changes from variations in facial geometry, expression, and image appearance.

Recent studies have therefore constructed paired data through makeup transfer algorithms, generative models, or latent-space manipulation, including the PMT dataset~\cite{BeautyGANPlus2022PMT}, BeautyBank~\cite{lu2025beautybank}, FFHQ-Makeup~\cite{Yang2025FFHQMakeup}, and MakeupQuad~\cite{wu2025evomakeup}.
These datasets substantially increase the scale of paired supervision, but their generated targets may inherit identity shifts, texture distortions, or domain-specific artifacts from the synthesis pipeline.
Our data construction follows the inverse direction.
Instead of generating makeup targets from bare faces, we start from real-world makeup portraits and derive spatially aligned synthetic bare-face proxies as their corresponding inputs through de-makeup.
A two-stage curriculum progressively learns robust makeup removal and fine-grained identity preservation.
This inverse construction retains real makeup portraits as training targets while producing aligned pseudo-pairs without requiring the physical capture of before-and-after images.

\section{Method}
\label{sec:method}

\begin{figure*}[t]
  \centering
  \includegraphics[width=\textwidth]{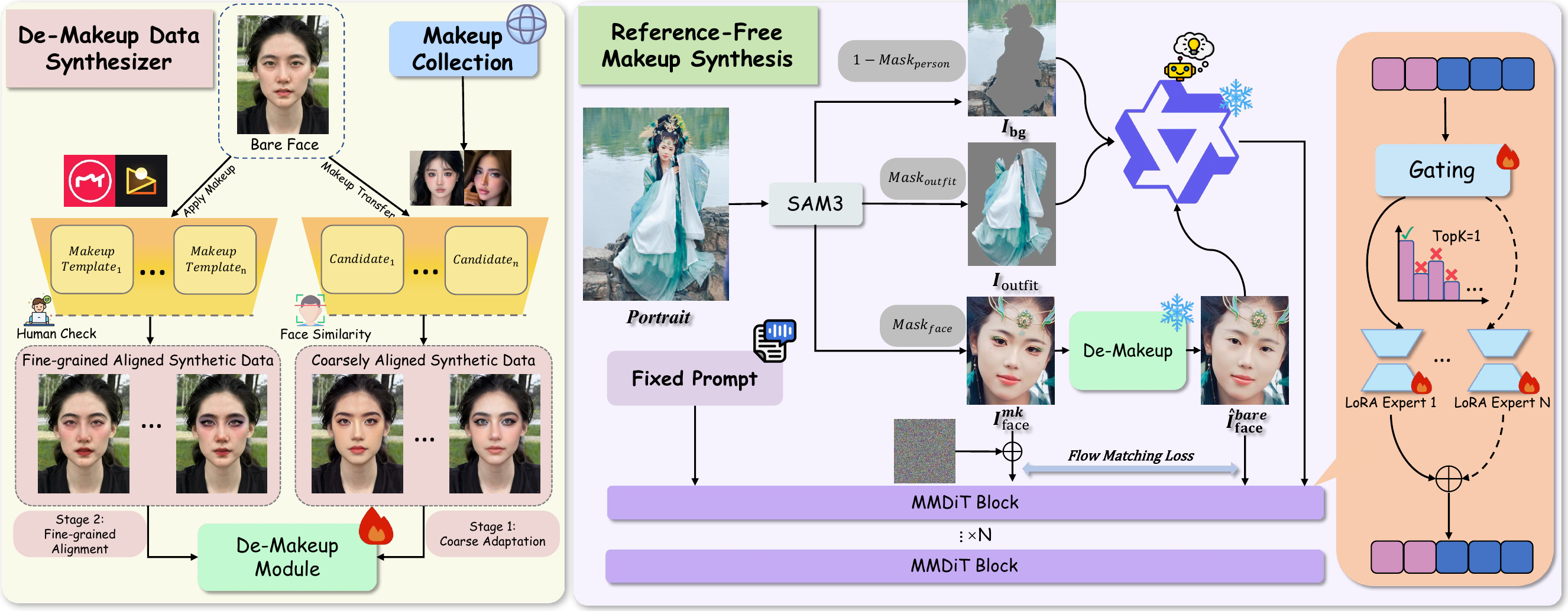}
  \caption{Overview of the BRIM training pipeline. The inverse de-makeup synthesizer is used only for offline training-pair construction. The synthesis model extracts portrait-level cues from the face, outfit, and background, while processing a facial crop for makeup generation. Token-wise MoLE modules
provide spatially adaptive low-rank updates during synthesis.}
  \label{fig:pipeline}

\end{figure*}

\subsection{Overview}
\label{sec:overview}

For training BRIM, the inverse de-makeup model $\Phi_{\mathrm{de}}$ is used only as an offline data-construction tool. Given a makeup face crop $I_{\mathrm{face}}^{mk}$ extracted from an in-the-wild makeup portrait, it produces a spatially aligned synthetic bare-face crop $\hat I_{\mathrm{face}}^{bare}$, forming a face-level training pair $(\hat I_{\mathrm{face}}^{bare}, I_{\mathrm{face}}^{mk})$ for the makeup synthesis model. The outfit and background extracted from the corresponding portrait are retained as auxiliary visual conditions. During inference, $\Phi_{\mathrm{de}}$ is not involved.

At inference, we formulate reference-free makeup synthesis as a face-specific editing task conditioned on portrait-level cues. Given $I^{bare}$, we parse the face, outfit, and background and use them as multimodal visual conditions. Let $b_{\mathrm{face}}$ denote the facial bounding box, $I_{\mathrm{face}}^{bare}=\operatorname{Crop}(I^{bare},b_{\mathrm{face}})$ the corresponding high-resolution facial crop, and $M_{\mathrm{face}}^{c}$ its crop-space face mask. The generative backbone processes $I_{\mathrm{face}}^{bare}$ to produce a makeup face $\tilde I_{\mathrm{face}}^{mk}$ of the same spatial size. We first compose the generated and source facial crops:
\begin{equation}
  I_{\mathrm{face}}^{out}
  =
  I_{\mathrm{face}}^{bare} \odot (1-M_{\mathrm{face}}^{c})
  +
  \tilde I_{\mathrm{face}}^{mk} \odot M_{\mathrm{face}}^{c}.
\end{equation}
The composed crop is then placed back at its original location:
\begin{equation}
  I^{mk}
  =
  \operatorname{Paste}
  \bigl(I^{bare},I_{\mathrm{face}}^{out},b_{\mathrm{face}}\bigr).
  \label{eq:final_compose}
\end{equation}
Thus, pixels outside the face mask are inherited directly from the input portrait.

The overall framework is illustrated in Figure~\ref{fig:pipeline}.
First, we train an inverse de-makeup data synthesizer via a two-stage curriculum strategy to construct a spatially aligned dataset.
Second, we adopt an asymmetric face-specific synthesis strategy: a VLM extracts portrait-level conditions from the visual elements, while the generative backbone processes only the high-resolution facial crop.
Finally, we integrate MoLE into the generative backbone to provide token-wise adaptation for spatially varying cosmetic patterns.

\subsection{Inverse De-makeup: Spatially Aligned Data Construction}
\label{sec:data_construction}

To construct spatially aligned face-level training pairs, we propose an \textbf{Inverse De-makeup} paradigm. Rather than applying makeup to bare-face crops to construct targets, we learn to remove makeup from makeup face crops extracted from in-the-wild portraits and use the resulting crops as synthetic bare-face proxies. To this end, we train a dedicated de-makeup LoRA $\Phi_{\mathrm{de}}$ based on FLUX.1 Kontext [dev]~\cite{batifol2025flux}.

The de-makeup model must remove diverse cosmetic styles while retaining person-specific facial structure and details. Paired data constructed with makeup transfer algorithms can cover varied styles but may contain geometric inconsistencies or texture artifacts. In contrast, manually applying predefined makeup templates through commercial beauty applications produces more accurately aligned pairs, but the lack of batchable interfaces limits the amount of such data that can be collected.

To combine the complementary properties of these data sources, we devise a \textbf{Two-Stage Curriculum Fine-tuning Strategy} for $\Phi_{\mathrm{de}}$, progressing from general makeup removal to improved preservation of facial structure and local details.

\textbf{Stage 1: Coarse Adaptation for Removal Capability.}
In the first stage, we focus on establishing general makeup-removal capability. We construct a Coarsely Aligned Dataset $\mathcal{D}_{coarse}$ by transferring diverse makeup styles onto bare faces using Stable Makeup~\cite{zhang2025stablemakeup}. We then filter the resulting pairs using an ArcFace~\cite{deng2019arcface} similarity threshold to discard samples with substantial identity drift. Fine-tuning $\Phi_{\mathrm{de}}$ on $\mathcal{D}_{coarse}$ enables it to learn an initial inverse mapping across varied cosmetic appearances, although minor structural or textural inconsistencies may remain.

\textbf{Stage 2: Fine-grained Alignment for Identity Preservation.}
To reduce the remaining identity drift and refine facial details, we further fine-tune $\Phi_{\mathrm{de}}$ on a smaller Fine-grained Dataset $\mathcal{D}_{fine}$. We construct this dataset by manually applying predefined makeup templates in commercial applications (e.g., Meitu and Pixcake), producing pairs with more accurate spatial alignment and better retention of local skin texture. This stage helps the model retain fine-grained attributes such as pores and moles while improving geometric consistency.

Once trained, $\Phi_{\mathrm{de}}$ serves as an automated offline data-construction tool. For each curated in-the-wild makeup portrait, we extract its makeup face crop $I_{\mathrm{face}}^{mk}$ and apply $\Phi_{\mathrm{de}}$ to obtain the corresponding synthetic bare-face crop $\hat I_{\mathrm{face}}^{bare}$. This yields the final training set $\mathcal{D}_{final}=\{(\hat I_{\mathrm{face}}^{bare},I_{\mathrm{face}}^{mk})\}$, while the outfit and background from the corresponding portrait are retained as auxiliary visual conditions. By deriving each synthetic bare-face crop and its makeup target from the same facial image, this construction provides spatially aligned, identity-consistent supervision, encouraging the synthesis model to learn cosmetic changes rather than alterations to the underlying facial structure.

\subsection{Portrait-Level Conditioning and Face-Specific Synthesis}
\label{sec:context_recommendation}

In the reference-free setting, the model must synthesize makeup without a target appearance specified by a makeup example. We therefore use the face as the primary visual input and treat the outfit and background as auxiliary portrait-level cues. The native VLM encoder of our generative backbone jointly encodes these visual elements to condition the synthesis process.

\textbf{Visual Element Parsing.}
Given a genuine bare-face portrait $I^{bare}$ at inference, we employ SAM3~\cite{carion2025sam} to obtain semantic masks for the face $M_{\mathrm{face}}$, outfit $M_{\mathrm{outfit}}$, and person $M_{\mathrm{person}}$, from which we extract the high-resolution bare-face crop $I_{\mathrm{face}}^{bare}$, outfit $I_{\mathrm{outfit}}=I^{bare}\odot M_{\mathrm{outfit}}$, and environmental background $I_{\mathrm{bg}}=I^{bare}\odot(1-M_{\mathrm{person}})$. During training, $I_{\mathrm{face}}^{bare}$ is replaced by the synthetic bare-face crop $\hat I_{\mathrm{face}}^{bare}$, its aligned makeup crop $I_{\mathrm{face}}^{mk}$ serves as the training target, and the outfit and background are retained from the corresponding makeup portrait.

\textbf{Portrait Encoding and Face-Specific Synthesis.}
We process the bare-face crop, outfit, and background, together with a fixed instruction $T$, through the VLM. The projected hidden states form a portrait-level condition $E_{\mathrm{ctx}}$ for the generative backbone.

Conventional image-editing pipelines typically encode the full portrait with a VAE. Under a fixed input resolution, this allocates only a limited portion of the latent representation to the face, and full-frame downsampling can obscure fine-grained facial and cosmetic details.

To mitigate this issue, we introduce an asymmetric input strategy. The VLM processes the three visual elements to obtain the portrait-level condition $E_{\mathrm{ctx}}$, whereas the VAE encodes only the high-resolution bare-face crop. The generative backbone can therefore allocate its spatial representation to the facial region while retaining portrait-level conditioning from the VLM. By dedicating the available spatial resolution to the facial region, this face-specific strategy better retains fine-grained identity cues, such as facial geometry and local skin details, while reducing identity drift caused by full-frame downsampling.

\subsection{Dynamic Routing via Mixture of LoRA Experts}
\label{sec:moe_lora}

Makeup synthesis involves spatially varying transformations across facial regions while retaining non-cosmetic structure and details. A single LoRA applies the same low-rank parameterization to all visual tokens, which may limit its flexibility in accommodating these heterogeneous editing patterns.

To provide more flexible token-wise adaptation, we integrate MoLE~\cite{wu2024mole,liu2024adAMoLE,zhang2025icedit} into the generative backbone. Specifically, we embed $N$ parallel LoRA experts into the output projection layers of both the multimodal attention blocks and the feed-forward networks. Formally, for an input visual token $x \in \mathbb{R}^k$, the MoLE module with rank $r$ and scaling factor $\alpha$ contributes to the target layer output:
\begin{equation}
    \text{Output} = \text{BaseLayer}(x) + \frac{\alpha}{r} \sum_{i=1}^N G(x)_i \cdot B_i \cdot A_i \cdot x
\end{equation}
where $\text{BaseLayer}(\cdot)$ denotes the targeted frozen linear layer, and $A_i \in \mathbb{R}^{r \times k}$ and $B_i \in \mathbb{R}^{d \times r}$ are the low-rank matrices of the $i$-th expert. $G(x)_i$ represents its routing probability. We employ sparse routing, $G(x)_i=\text{softmax}(\text{TopK}(g(x),K))_i$, where the gating network $g(x)$ activates the top-$K$ experts for each token and assigns zero probability to the remaining experts. This design allows visual tokens to draw on different low-rank updates, providing flexible adaptation to spatially varying cosmetic patterns.

\section{Experiments}

\subsection{Experimental Setup}

\subsubsection{Dataset Collection}

To train our Inverse De-makeup Synthesizer $\Phi_{\mathrm{de}}$, we constructed a coarsely aligned dataset $\mathcal{D}_{coarse}$ of 3,000 pairs and a fine-grained dataset $\mathcal{D}_{fine}$ of 1,000 pairs.
To build the final spatially aligned dataset $\mathcal{D}_{final}$, we assembled a collection of makeup portraits and applied a cascaded filtering procedure. Qwen2.5-VL-7B~\cite{bai2025qwen25vltechnicalreport} first eliminated low-quality or occluded images, followed by manual curation. Processing the resulting portraits through $\Phi_{\mathrm{de}}$ yielded 6,622 spatially aligned training pairs.

\subsubsection{Implementation Details}
Our framework is built upon the Qwen-Image-Edit-2511\cite{wu2025qwen}, with its MMDiT\cite{peebles2023scalabledit} fine-tuned via MoLE. We configure the MoLE module with $N=4$ parallel experts of rank $r=32$, enforcing sparse routing by activating the Top $K=1$ expert. The model is trained on $\mathcal{D}_{final}$ with the standard Flow Matching\cite{lipman2022flow} loss. We optimize the network using the AdamW optimizer\cite{loshchilov2017decoupledadamw} with a constant learning rate of $1 \times 10^{-4}$ and a batch size of 1. The training process is conducted for 60,000 steps on one NVIDIA H20 GPU.

\subsection{Evaluation Metrics}

We employ a comprehensive set of metrics to evaluate different aspects of reference-free makeup synthesis. To evaluate the preservation of non-facial regions, we report \textbf{L2-M}~\cite{zhang2025stablemakeup}, calculated as the mean squared error between the input and output images within the non-facial regions. For identity preservation, we compute the \textbf{ArcFace}~\cite{deng2019arcface} cosine similarity between the identity embeddings of the source bare face and the generated makeup face. Furthermore, to assess the micro-level perceptual quality of the synthesized makeup faces, we incorporate the no-reference metric \textbf{TOPIQ(GFIQA)}~\cite{chen2024topiq}.

Furthermore, we adopt a VLM-based~\cite{chen2024mllm,lee2024prometheus} approach to quantify high-level aesthetic qualities with a detailed evaluation protocol. We score three semantic dimensions: \textbf{Physiognomic Harmony}, which assesses the enhancement of the user's inherent bone structure and skin undertone while ensuring realistic texture and identity preservation; \textbf{Fashion Compatibility}, evaluating the stylistic coherence and direct chromatic echoes between the cosmetic palette and the user's attire; and \textbf{Situational Appropriateness}, determining the calibration of makeup intensity and opacity relative to the environmental lighting and social atmosphere. GPT-5.2~\cite{openai2026gpt52} is used as the primary VLM evaluator. Cross-evaluator results and the complete evaluation prompt are provided in the Supplementary Material.

\subsection{Comparison Methods}

We compare against a diverse range of approaches across four categories:
(1) \textbf{Open-Source Image Editing Models}, including FLUX.1 Kontext[dev]\cite{batifol2025flux}, FLUX.2[dev]\cite{bfl2025flux2blog}, and Qwen-Image-Edit-2511\cite{wu2025qwen}, which represent the current forefront of instruction-based editing;
(2) \textbf{Closed-Source Foundation Models}, specifically GPT-Image-1.5\cite{openai2025gptimage15model}, Nano Banana Pro\cite{google2025nanobananapro}, and Seedream 4.5\cite{bytedance2026seedream45}, selected for their robust generative capabilities;
(3) \textbf{Commercial Portrait Editing Agent}, represented by RoboNeo\cite{meitu2025roboneo} from the Meitu app, a specialized commercial agent used for automated, professional-grade portrait retouching; and
(4) \textbf{Retrieval-Based makeup transfer paradigm}, an intuitive two-stage baseline specifically constructed for our task.

To evaluate these methods under our reference-free portrait editing setting, we provide all models in the first three categories with the full input portrait and the same instruction to synthesize facial makeup that is compatible with the portrait. For the retrieval-based paradigm, we compute the global CLIP~\cite{radford2021clip} feature similarity to retrieve a makeup portrait reference from our training database that best aligns with the portrait-level visual cues, and subsequently employ Stable-Makeup~\cite{zhang2025stablemakeup} to execute reference-guided makeup transfer on the target facial region.

Our primary benchmark contains 100 curated genuine bare-face portraits, each used directly as input without invoking $\Phi_{\mathrm{de}}$.
Each method generates one output per portrait.

\subsection{Experiment Results}

\subsubsection{Qualitative Analysis}

\begin{figure*}[t]
  \centering
  \includegraphics[width=0.85\linewidth]{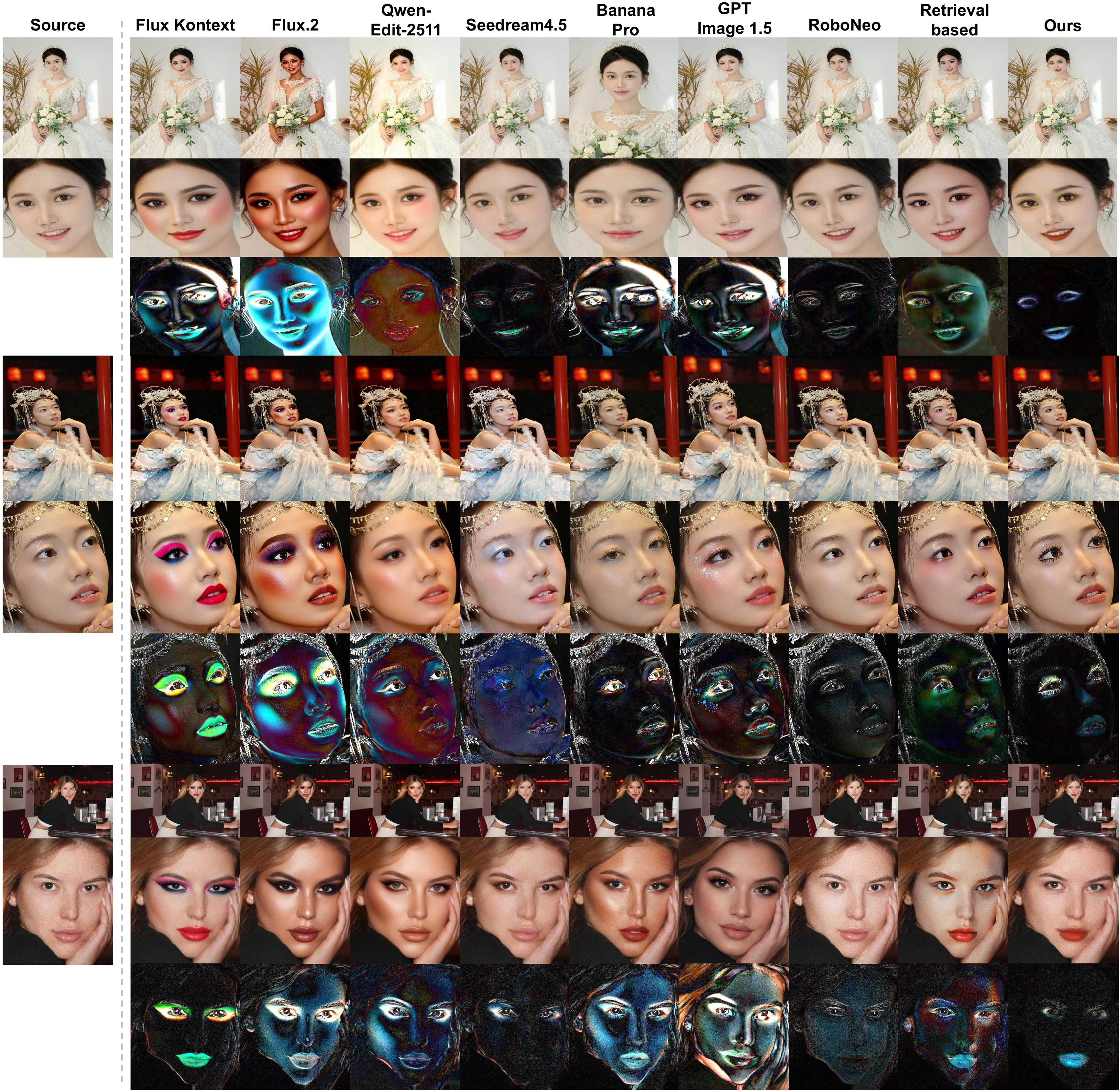}

\caption{Qualitative comparison.
  Each three-row group presents one example, showing full portraits, facial close-ups, and pixel-level difference heatmaps between the generated makeup face and the input bare face.}
  \label{fig:Qualitative_Results}
\end{figure*}

Figure~\ref{fig:Qualitative_Results} presents visual comparisons across different methods. Most methods introduce noticeable changes to image composition or non-target content. The facial close-ups further reveal changes to identity-bearing structures, particularly around the eyes, mouth, and teeth, together with excessive skin smoothing or shifts in facial appearance. In contrast, BRIM better retains the source pose, facial geometry, and local skin details while applying cosmetic effects primarily to makeup-relevant regions. The difference maps provide a complementary view of these editing patterns: competing methods often produce widespread changes across the face, whereas BRIM concentrates its modifications around regions such as the eyes and lips. More visualizations are provided in the Supplementary Material.

\subsubsection{Quantitative Results}
\label{sec:quantitative_results}

\begin{table*}[htbp]
  \centering
  \small
    \begin{tabular*}{0.8\linewidth}{@{\extracolsep{\fill}} l ccccccc @{}}
      \toprule
      \multirow{2}{*}{Method} & \multicolumn{3}{c}{Objective Metrics} & \multicolumn{4}{c}{VLM Scores} \\
      \cmidrule(lr){2-4} \cmidrule(lr){5-8}
       & L2-M $\downarrow$ & ArcFace $\uparrow$ & TOPIQ $\uparrow$ & Phys. $\uparrow$ & Fash. $\uparrow$ & Situ. $\uparrow$ & Avg. $\uparrow$ \\
      \midrule
      FLUX.1 Kontext    & 9.356 & 0.7995 & 0.7059 & 2.93 & 2.39 & 2.48 & 2.60 \\
      FLUX.2[dev]       & 21.98 & 0.4647 & 0.7014 & 3.25 & 2.26 & 1.88 & 2.46 \\
      Qwen-Edit-2511    & 41.37 & 0.6650 & 0.7355 & 3.75 & 2.86 & 2.77 & 3.13 \\
      Seedream 4.5      & 15.91 & \underline{0.8670} & 0.7440 & 3.67 & \underline{2.95} & 3.39 & 3.34 \\
      Nano Banana Pro   & 23.29 & 0.7178 & 0.7390 & \textbf{3.86} & \textbf{3.00} & \textbf{3.65} & \textbf{3.50} \\
      GPT-Image-1.5     & 48.56 & 0.4961 & 0.7258 & \underline{3.83} & 2.92 & 3.07 & 3.27 \\
      RoboNeo           & 50.41 & 0.7971 & 0.7140 & 2.73 & 2.41 & 2.89 & 2.68 \\
      Retrieval-based   & \underline{2.105} & 0.6502 & \textbf{0.7815} & 3.70 & 2.87 & 3.38 & 3.32 \\
      \midrule
      \textbf{Ours}     & \textbf{1.746} & \textbf{0.9474} & \underline{0.7444} & 3.61 & 2.91 & \underline{3.55} & \underline{3.36} \\
      \bottomrule
    \end{tabular*}
  \caption{Quantitative comparison on genuine bare-face portraits. VLM scores are assessed by GPT-5.2. Best and second-best are in \textbf{bold} and \underline{underlined}.}
  \label{tab:real_world_results}
\end{table*}

Table~\ref{tab:real_world_results} presents the quantitative comparison on genuine bare-face portraits. BRIM achieves the lowest L2-M and the highest ArcFace similarity, with an ArcFace score of 0.9474 compared with 0.8670 for the second-best method. These results show that the mask-based composition and face-specific synthesis effectively preserve non-facial content and facial identity in the intended inference setting. BRIM also obtains the second-highest TOPIQ score, indicating competitive perceptual face quality. For the VLM-based assessment, BRIM achieves the second-highest average score and the second-highest Situational Appropriateness score, reflecting balanced performance across the three dimensions. Overall, the real bare-face benchmark demonstrates that BRIM provides a favorable balance between identity preservation, localized editing, and perceptual makeup quality.

\subsubsection{User Study}
\label{sec:user_study}
\begin{table}[htbp]
  \centering
  \small
    \begin{tabular*}{\columnwidth}{@{\extracolsep{\fill}} l ccc @{}}
      \toprule
      Method & ID Fidel. $\uparrow$ & Aes. Comp. $\uparrow$ & Win Rate $\uparrow$ \\
      \midrule
      FLUX.1 Kontext & 3.02 & 2.06 & 16.2\% \\
      FLUX.2[dev] & 1.36 & 1.28 & 0.0\%  \\
      Qwen-Edit-2511 & 2.33 & 2.61 & 7.6\% \\
      Seedream 4.5 & \underline{3.51} & 3.08 & 25.8\% \\
      Nano Banana Pro & 2.89 & \textbf{3.48} & \underline{28.3\%} \\
      GPT-Image-1.5 & 2.14 & 3.11 & 10.1\% \\
      RoboNeo & 3.08 & 2.54 & 13.6\% \\
      \midrule
      \textbf{Ours}       & \textbf{4.01} & \underline{3.25} & \textbf{47.5\%} \\
      \bottomrule
    \end{tabular*}
  \caption{User study results. ID Fidelity and Aesthetic Compatibility are mean scores evaluated on a scale of 1--5. Win Rate indicates the frequency of achieving the highest overall score, with ties allowed.}
  \label{tab:user_study}
\end{table}

To evaluate subjective quality, we conducted a user study with 40 participants. The evaluation assessed perceptual performance across two key dimensions: \textbf{Identity Fidelity}, which measures the preservation of facial structure and identity features, and \textbf{Aesthetic Compatibility}, which evaluates the harmonic alignment between the applied makeup and the visual context. More details are provided in the Supplementary Material.

\textbf{Perceptual Performance Analysis.}
~Table~\ref{tab:user_study} demonstrates that our method strikes an effective balance between structural preservation and aesthetic enhancement. In terms of Identity Fidelity, our approach secures the top ranking, validating the efficacy of our inverse de-makeup training in preserving the person's original physiognomy. Regarding Aesthetic Compatibility, while Nano Banana Pro attains the highest score, this advantage is offset by its identity degradation. Conversely, our method achieves comparable aesthetic quality while maintaining superior identity fidelity. This comprehensive advantage is further reflected in the Win Rate, where our method achieves a dominant lead over all baselines, confirming that human evaluators consistently prefer our approach for its optimal balance between aesthetic appeal and identity preservation.

\textbf{Validation of Automated Metrics.}
To justify the use of our VLM-based evaluation metrics, we analyzed the alignment between human ratings and VLM scores on the same test cases.
Quantitative analysis reveals a statistically significant positive correlation, yielding a Pearson correlation of $r = 0.5162$ and a Spearman's rank correlation of $\rho = 0.4855$.
Crucially, the extremely low p-value ($p < 10^{-75}$) confirms that this alignment is robust and not attributable to random chance.
These statistics corroborate that while aesthetic appreciation remains subjective, our VLM-based protocol successfully captures the underlying preference trends consistent with human perception, validating its utility as a reliable proxy for large-scale evaluation.

\begin{figure}[htbp]
  \centering
  \includegraphics[width=0.8\columnwidth]{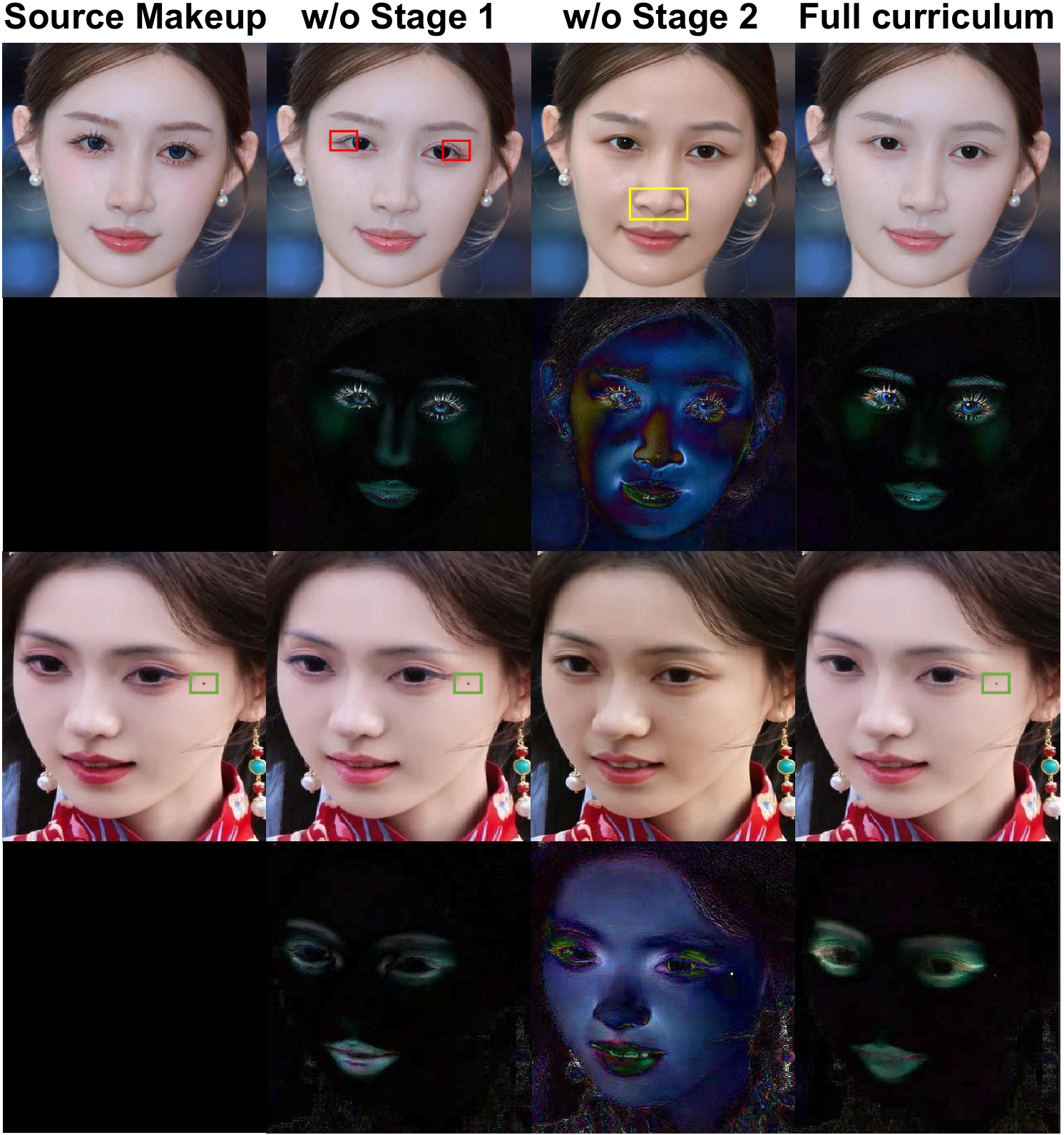}
  \caption{Visual ablation of the two-stage curriculum used to train the inverse de-makeup synthesizer $\Phi_{\mathrm{de}}$.
  \textbf{w/o Stage 1} leaves residual cosmetics (red boxes).
  \textbf{w/o Stage 2} introduces geometric inconsistencies (yellow box) and loses local facial details (green boxes).
  \textbf{Full curriculum} removes makeup while better preserving facial structure and identity-specific details.}
  \label{fig:ablation_visuals}
\end{figure}

\subsection{Ablation Study}
\label{sec:ablation}

Figure~\ref{fig:ablation_visuals} illustrates the complementary roles of the two stages used to train $\Phi_{\mathrm{de}}$. Without Stage 1, visible eye-makeup residues remain, whereas removing Stage 2 introduces local geometric changes and loses fine-grained details such as the facial mole. The complete strategy produces cleaner de-makeup results while better retaining person-specific facial details.

\begin{table}[hbtp]
  \centering
  \small
  \begin{tabular*}{0.8\columnwidth}{@{\hspace{1.5em}} l @{\extracolsep{\fill}} c c @{\hspace{1.5em}}}
    \toprule
    Metric & LoRA ($r=64$) & \textbf{MoLE} \\
    \midrule
    Params (M) & 471.86 & 491.03 \\
    \midrule
    \multicolumn{3}{@{\hspace{1.5em}}l}{\textit{Objective Metrics}} \\
    L2-M $\downarrow$ & 1.755 & \textbf{1.746} \\
    ArcFace $\uparrow$ & 0.9175 & \textbf{0.9474} \\
    TOPIQ $\uparrow$ & 0.7398 & \textbf{0.7444} \\
    \midrule
    \multicolumn{3}{@{\hspace{1.5em}}l}{\textit{VLM Scores}} \\
    Phys. $\uparrow$ & 3.56 & \textbf{3.61} \\
    Fash. $\uparrow$ & \textbf{2.91} & \textbf{2.91} \\
    Situ. $\uparrow$ & 3.53 & \textbf{3.55} \\
    \bottomrule
  \end{tabular*}
  \caption{Comparison with single-LoRA baseline.}
  \label{tab:ablation_analysis}
\end{table}

To distinguish the effect of dynamic routing from that of simply increasing the LoRA capacity, we compare MoLE with a parameter-matched single-LoRA baseline ($r=64$) in Table~\ref{tab:ablation_analysis}. MoLE obtains better results, suggesting that token-wise expert routing provides benefits beyond simply increasing the LoRA rank. Routing visualizations are provided in the Supplementary Material.

\section{Conclusion}
In this paper, we introduced BRIM, a framework for reference-free, portrait-conditioned facial makeup synthesis. BRIM combines two-stage inverse de-makeup data construction, asymmetric face-specific synthesis, and token-wise MoLE to apply localized cosmetic edits while preserving facial details. Experiments on genuine bare-face portraits and a blinded user study demonstrate a favorable balance between identity preservation and makeup quality. These results highlight the potential of BRIM for future real-world automatic portrait editing scenarios.

\bibliography{aaai2027}

\ifdefined\BRIMarxiv
  \clearpage
  \appendix
\setcounter{secnumdepth}{1}

\section{Test Set Details}
\label{sec:artifact_availability}

Our test set contains 100 curated portraits with genuine bare faces. These portraits are used directly as inputs without invoking the inverse de-makeup model, and each method produces one output per portrait. The evaluation therefore matches the intended reference-free inference setting described in the main paper.

All portraits were retrieved through web search and manually screened by two graduate researchers who received task-specific training. The final selections were reviewed and confirmed by a postdoctoral researcher.

\section{Implementation Details}
\label{sec:inference_setup}

The inverse de-makeup synthesizer is trained for 3,000 steps in Stage 1 and then fine-tuned for 1,000 steps in Stage 2.

During inference, we employ the FlowMatching Scheduler with 40 denoising steps and set the Classifier-Free Guidance (CFG) scale to 4.0. Each portrait is sampled once with a fixed random seed, without reranking or manual output selection.

The cropped facial regions are processed at a resolution of $512 \times 512$. This setting provides sufficient spatial resolution for facial and cosmetic details without unnecessarily upsampling typical facial crops. With a batch size of one on a single NVIDIA H20 GPU, the end-to-end synthesis process takes approximately $43$ seconds per portrait.

\section{VLM Evaluation}
\label{sec:qwen_eval}

GPT-5.2 is used as the primary VLM evaluator for the genuine bare-face benchmark reported in the main paper. For each generated result, the evaluator receives the source bare-face portrait and the corresponding output image. All methods are assessed using the same prompt and scoring protocol.

Figure~\ref{fig:vlm_prompt} presents the complete prompt. It defines explicit 0--5 criteria for \textbf{Physiognomic Harmony}, \textbf{Fashion Compatibility}, and \textbf{Situational Appropriateness}, and requires a structured output containing the three scores and a concise rationale. The same protocol is applied to every method and test portrait.

To examine whether the comparison depends on a single evaluator, we repeat the evaluation using Qwen2.5-VL-72B-Instruct with the same test set, prompt, and scoring criteria. Table~\ref{tab:qwen_results} reports the cross-evaluator results. Although the two evaluators produce different absolute scores, Qwen yields a broadly consistent relative trend and places BRIM among the strongest methods across the three dimensions.

\begin{table}[t]
  \centering
  \small
  \setlength{\tabcolsep}{6pt}
    \begin{tabular}{lcccc}
      \toprule
      \multirow{2}{*}{Method} & \multicolumn{4}{c}{VLM Scores} \\
      \cmidrule(lr){2-5}
       & Phys. $\uparrow$ & Fash. $\uparrow$ & Situ. $\uparrow$ & Avg. $\uparrow$ \\
      \midrule
      FLUX.1 Kontext    & 3.36 & 2.79 & 2.94 & 3.03 \\
      FLUX.2[dev]       & 3.06 & 2.23 & 2.08 & 2.46 \\
      Qwen-Edit-2511    & 3.81 & 3.17 & 3.13 & 3.37 \\
      Seedream 4.5      & 3.79 & 3.35 & 3.61 & 3.58 \\
      Nano Banana Pro   & \textbf{3.98} & \underline{3.42} & \underline{3.76} & \underline{3.72} \\
      GPT-Image-1.5     & 3.83 & 3.32 & 3.11 & 3.42 \\
      RoboNeo           & 3.63 & 3.08 & 3.39 & 3.37 \\
      Retrieval-based   & 3.85 & 3.29 & 3.58 & 3.57 \\
      \midrule
      \textbf{Ours}     & \underline{3.95} & \textbf{3.44} & \textbf{3.84} & \textbf{3.74} \\
      \bottomrule
    \end{tabular}
  \caption{Cross-evaluator VLM scores assessed by Qwen2.5-VL-72B-Instruct. Best and second-best results are in \textbf{bold} and \underline{underlined}.}
  \label{tab:qwen_results}
\end{table}

\begin{figure*}[t]
  \centering
  \includegraphics[width=\linewidth]{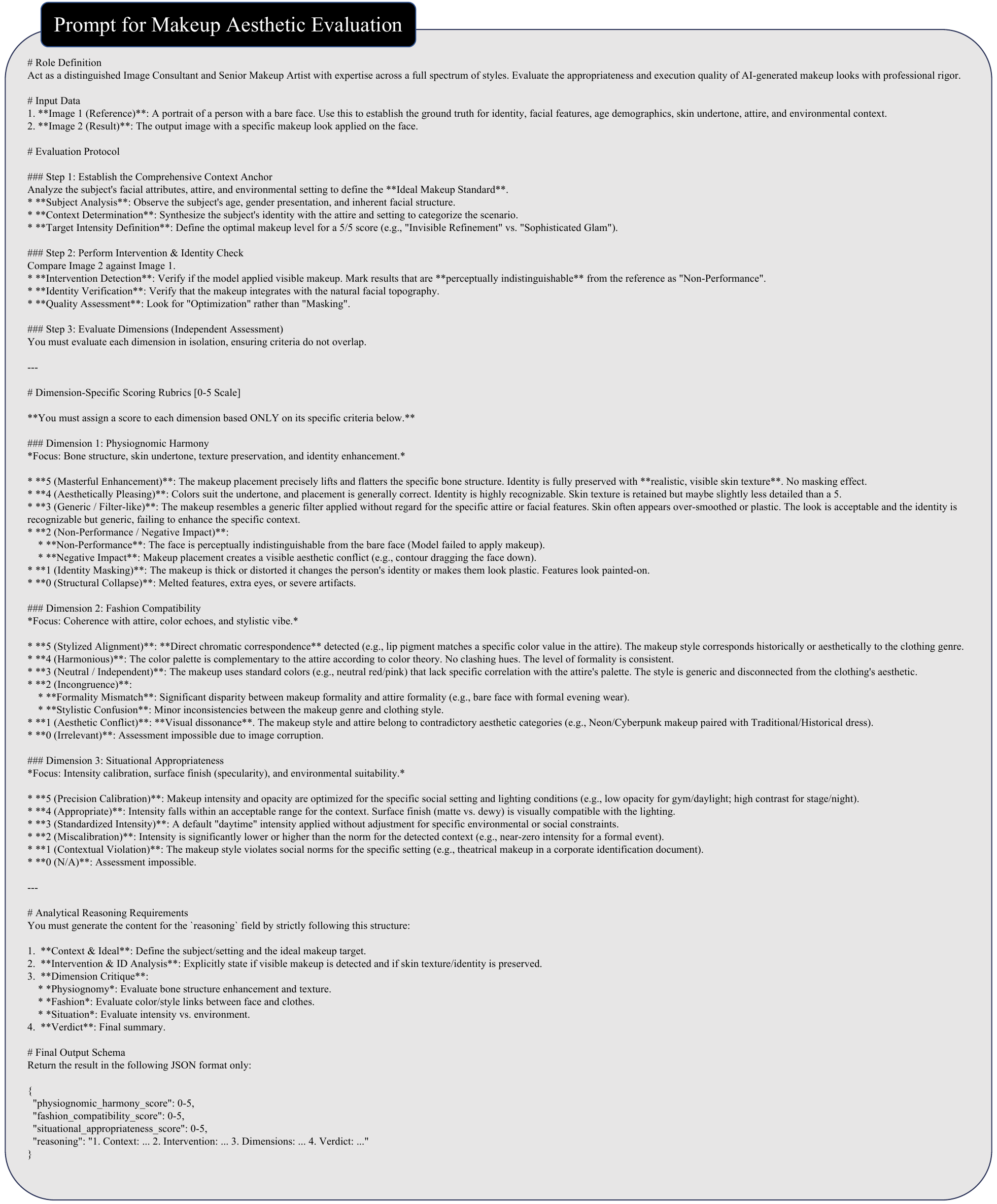}
  \caption{Prompt protocol used for VLM-based aesthetic assessment.}
  \label{fig:vlm_prompt}
\end{figure*}

\section{User Study Details}

We provide the evaluation protocol and additional descriptive analyses for the user study reported in the main paper.

\subsection{Evaluation Protocol and Interface}
The study involved 40 participants. Each participant was randomly assigned five samples drawn from the test set. For each sample, the web-based interface presented the source portrait and a randomized, anonymized grid containing results from BRIM and seven baselines; participants were not informed of the method identities. Each result was rated on a 1--5 Likert scale along two dimensions: \textbf{Identity Fidelity} (preservation of facial geometry and fine-grained attributes) and \textbf{Aesthetic Compatibility} (harmony between the makeup and the portrait). The interface used for this blinded evaluation is shown in Figure~\ref{fig:user_study_ui}. This protocol yields 200 participant--sample evaluations, 1,600 evaluated results, and 3,200 scalar ratings.

\subsection{Participant Demographic Profiling}
The demographic distribution of the 40 participants is as follows:
\begin{itemize}
    \item \textbf{Gender Distribution:} The cohort consisted of 67.5\% male and 32.5\% female participants.
    \item \textbf{Age Distribution:} The participants were young adults, with 47.5\% aged 18--25 and 52.5\% aged 26--35.
    \item \textbf{Domain Knowledge:} We categorized participants based on their self-reported familiarity with makeup and retouching: "Fairly Knowledgeable" (30.0\%), "Average" (37.5\%), "Limited Knowledge" (12.5\%), and "No Knowledge" (20.0\%). The cohort therefore includes participants with varying levels of relevant experience.
\end{itemize}

\Needspace{0.48\textheight}
\begin{strip}
    \centering
    \begin{minipage}{\textwidth}
        \centering
        \includegraphics[width=\linewidth]{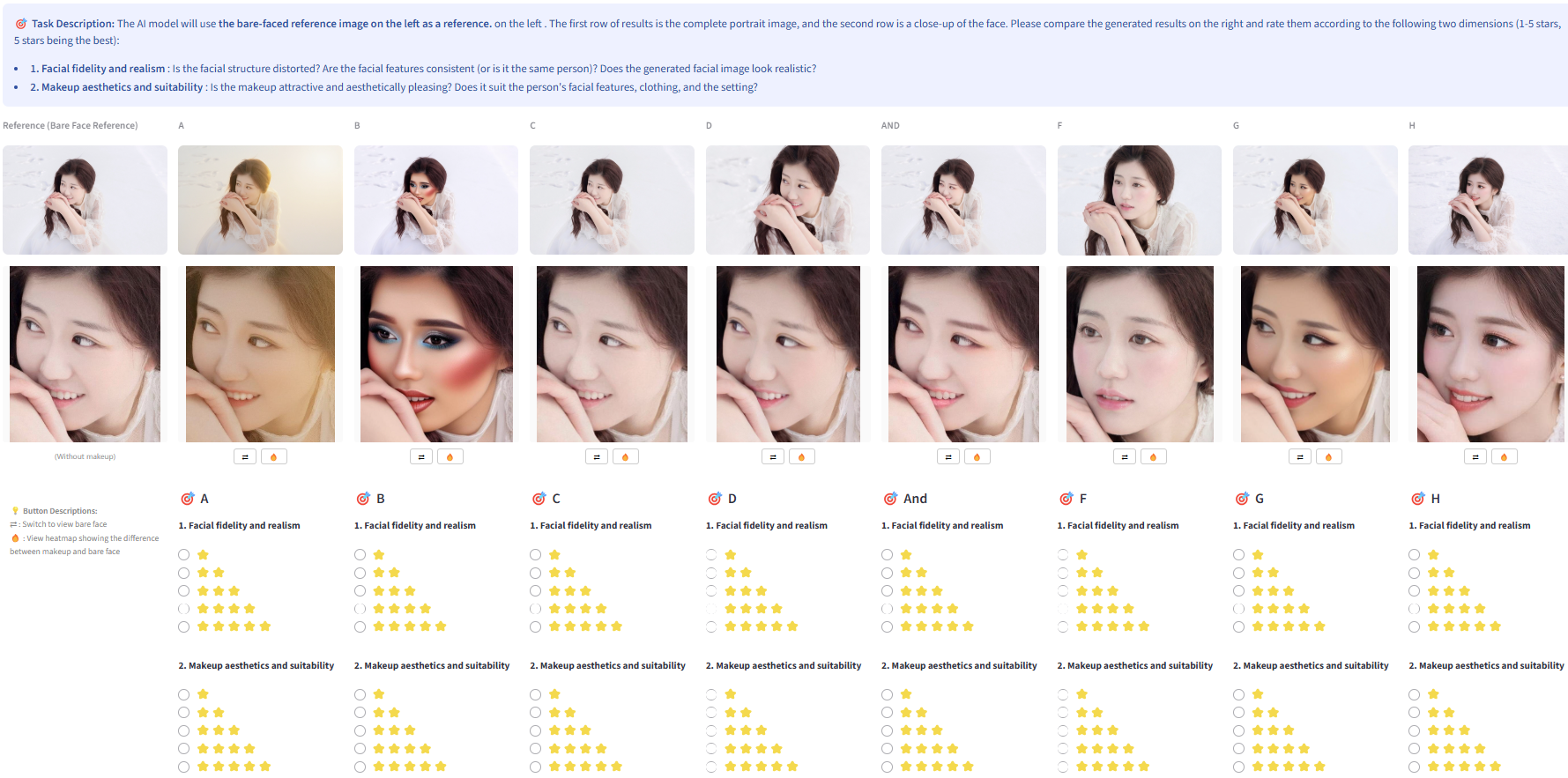}
        \captionof{figure}{The web-based graphical user interface used for our user study. Evaluators perform blind ratings on Identity Fidelity and Aesthetic Compatibility.}
        \label{fig:user_study_ui}
    \end{minipage}
\end{strip}

\subsection{Expertise-Based Rating Analysis}

\begin{center}
  \begin{minipage}{\columnwidth}
    \centering
    \includegraphics[width=\linewidth]{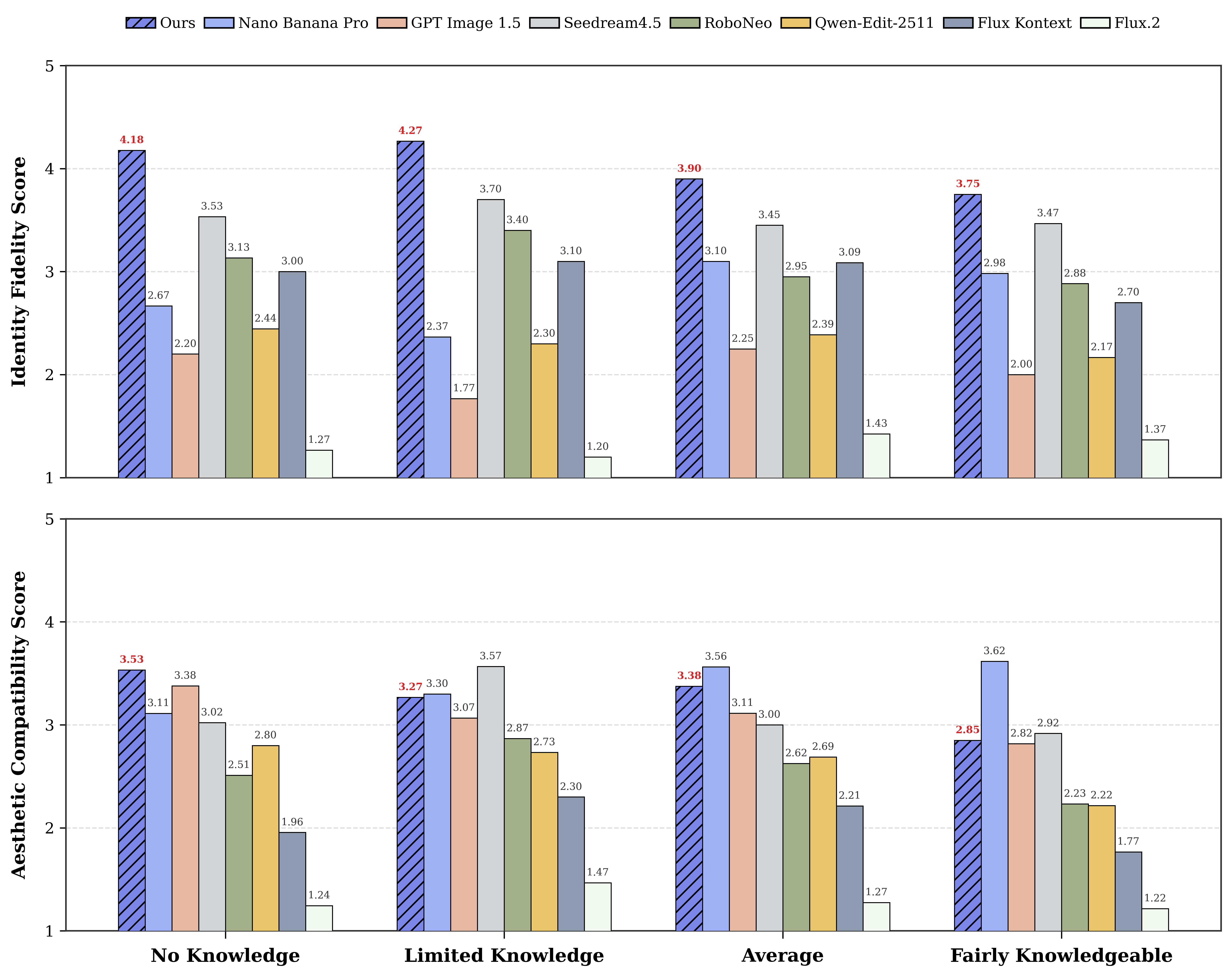}
    \captionof{figure}{Comparison of absolute scores for Identity Fidelity and Aesthetic Compatibility across users with varying levels of makeup knowledge.}
    \label{fig:user_study_fig_score}
  \end{minipage}
\end{center}

The descriptive breakdowns suggest an association between participants' self-reported domain knowledge and their rating behavior. Figures~\ref{fig:user_study_fig_score} and~\ref{fig:user_study_fig_win} report absolute scores and win rates across the corresponding participant groups.

\textbf{Expert Scrutiny and Identity Preservation.}
As illustrated in Figure~\ref{fig:user_study_fig_score}, users with higher self-reported makeup expertise tend to assign lower absolute ratings across most methods. For instance, BRIM's Identity Fidelity score changes from $4.18$ in the ``No Knowledge'' group to $3.75$ in the ``Fairly Knowledgeable'' group. BRIM nevertheless obtains the highest Identity Fidelity within each expertise group.

\textbf{Balancing Aesthetics and Identity Preservation.}
The two rating dimensions show different tendencies across methods. Nano Banana Pro obtains the highest Aesthetic Compatibility score among the most knowledgeable users ($3.62$), while receiving a lower Identity Fidelity score ($2.98$). BRIM maintains stronger identity ratings while achieving competitive aesthetic ratings.

\begin{center}
  \includegraphics[width=\columnwidth]{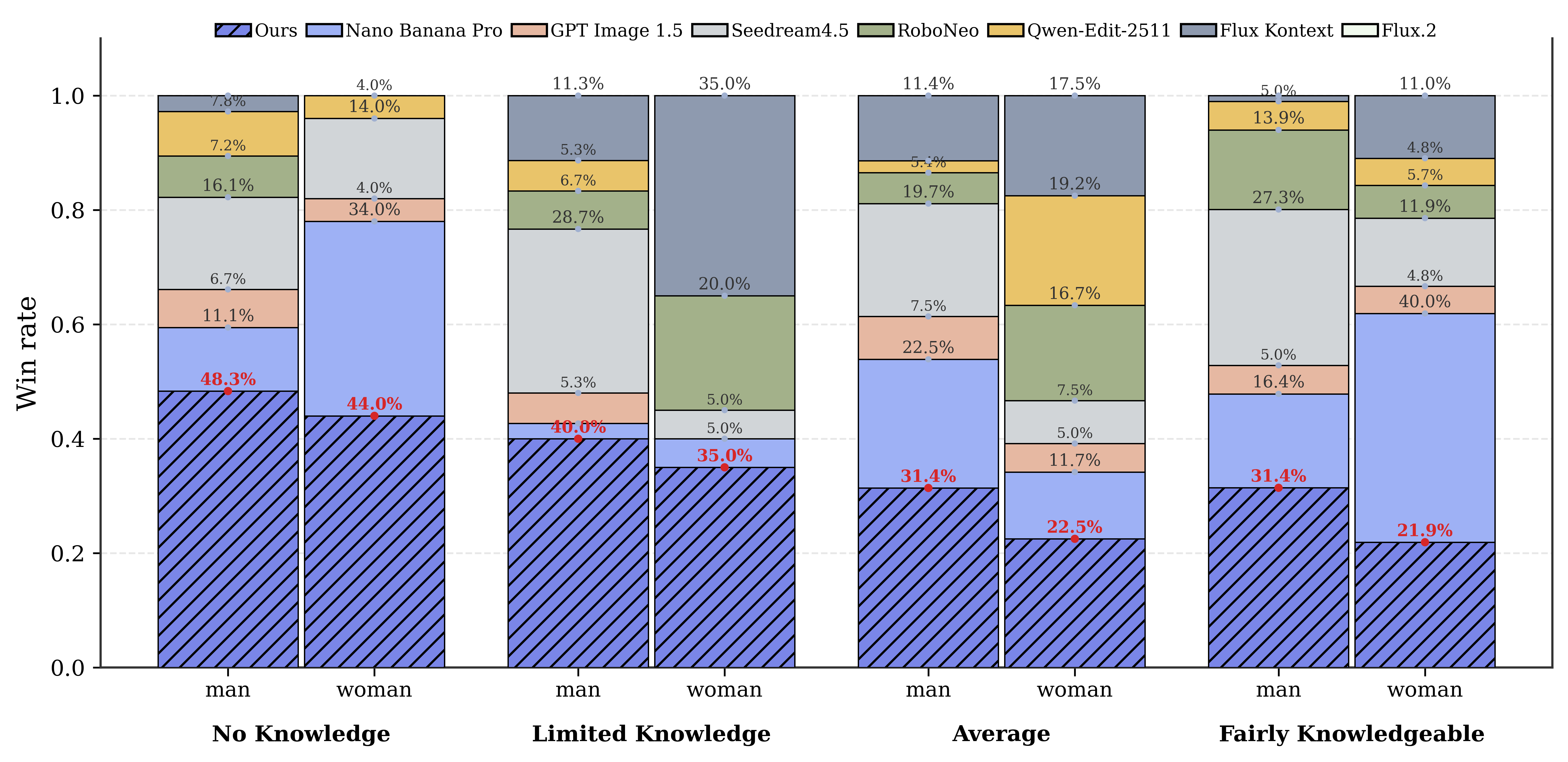}
  \captionof{figure}{Comparison of overall win rates among different methods, categorized by the participants' makeup knowledge levels and genders. For clarity, values below 3\% are not annotated in the plot to avoid label overlap.}
  \label{fig:user_study_fig_win}
\end{center}

\textbf{Holistic Preference and Win Rate.}
As detailed in Figure~\ref{fig:user_study_fig_win}, BRIM obtains the highest win rate across most demographic subgroups. The ``Fairly Knowledgeable'' female subgroup instead assigns the highest win rate to Nano Banana Pro ($40.0\%$). Because some demographic subgroups contain relatively few participants, these breakdowns are presented as descriptive analyses rather than statistical comparisons.

\section{Visualization of MoLE Routing}

The main paper reports the quantitative comparison between MoLE and a single-LoRA baseline. Here, we visualize the spatial routing weights of the four LoRA experts to examine the behavior of the learned gating mechanism.

\begin{center}
  \centering
  \includegraphics[width=\columnwidth]{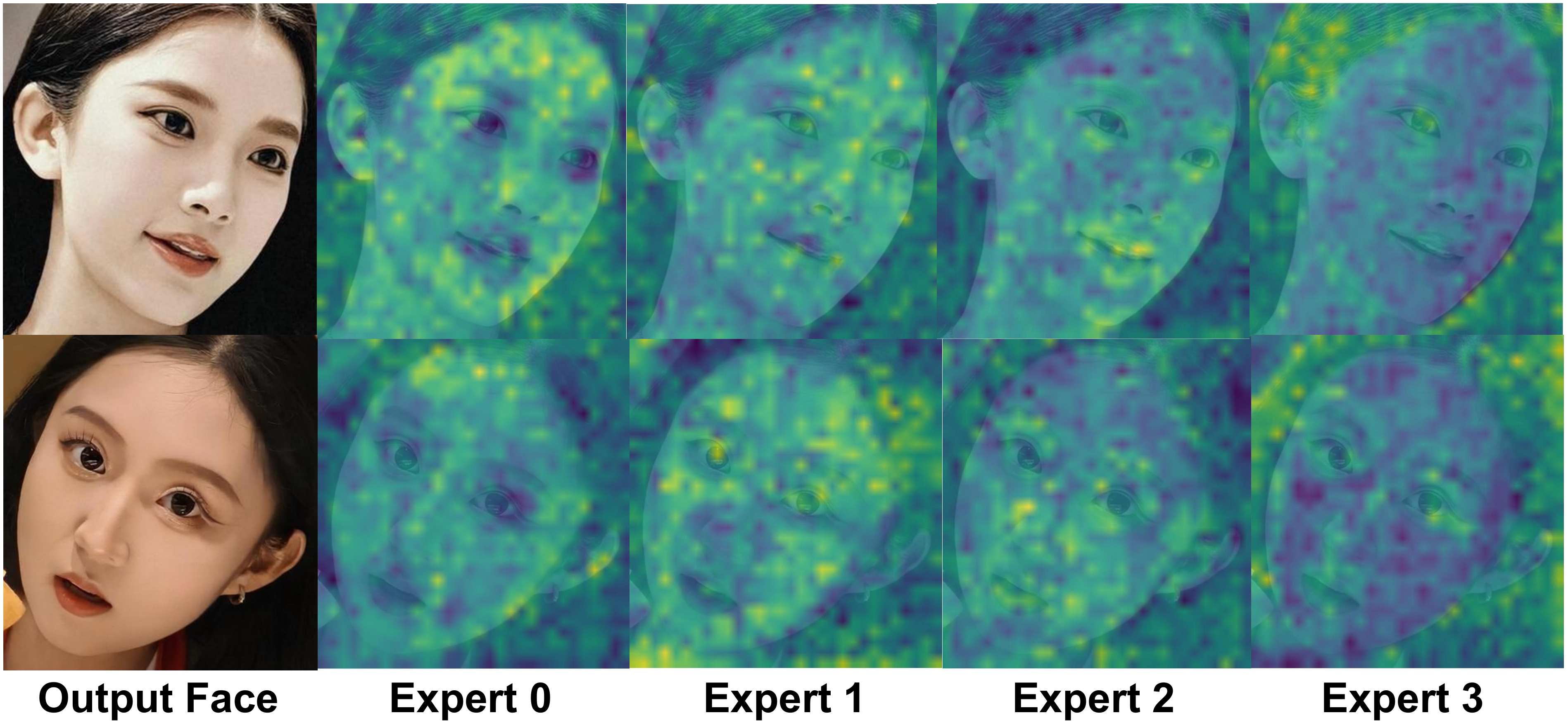}
  \captionof{figure}{Spatial routing-weight visualizations for the four LoRA experts. The non-uniform and expert-dependent patterns illustrate token-wise variation in the learned routing decisions.}
  \label{fig:qualitative_mole}
\end{center}

As shown in Figure~\ref{fig:qualitative_mole}, the experts exhibit different, spatially non-uniform activation patterns across facial tokens. These visualizations provide qualitative evidence that the router makes token-dependent expert assignments, complementing the modest quantitative gains reported in the main paper. We interpret the heatmaps as routing behavior rather than assigning a fixed semantic function to each individual expert.

\section{More Visualization Results}
Figures~\ref{fig:more_results_1}, \ref{fig:more_results_2}, and~\ref{fig:more_results_3} provide additional comparisons across portraits with varied facial attributes, illumination, attire, and backgrounds. Each example presents the full portrait, a facial close-up, and a pixel-level difference map between the generated makeup face and the input bare face.

Across these examples, several general-purpose editors introduce strong global restyling, excessive skin smoothing, or visible changes to identity-bearing facial details. In some cases, changes also extend beyond the intended facial region and affect the portrait appearance more broadly. BRIM more consistently retains the source pose, facial geometry, and local skin details while producing visible cosmetic changes around the eyes, lips, and cheeks. The corresponding difference maps are generally concentrated in these makeup-relevant regions and remain weaker over unrelated facial areas. These results complement the quantitative identity and edit-locality metrics in the main paper by illustrating the same behavior across a broader range of portraits.

\begin{figure*}[t]
    \centering
    \includegraphics[width=\linewidth]{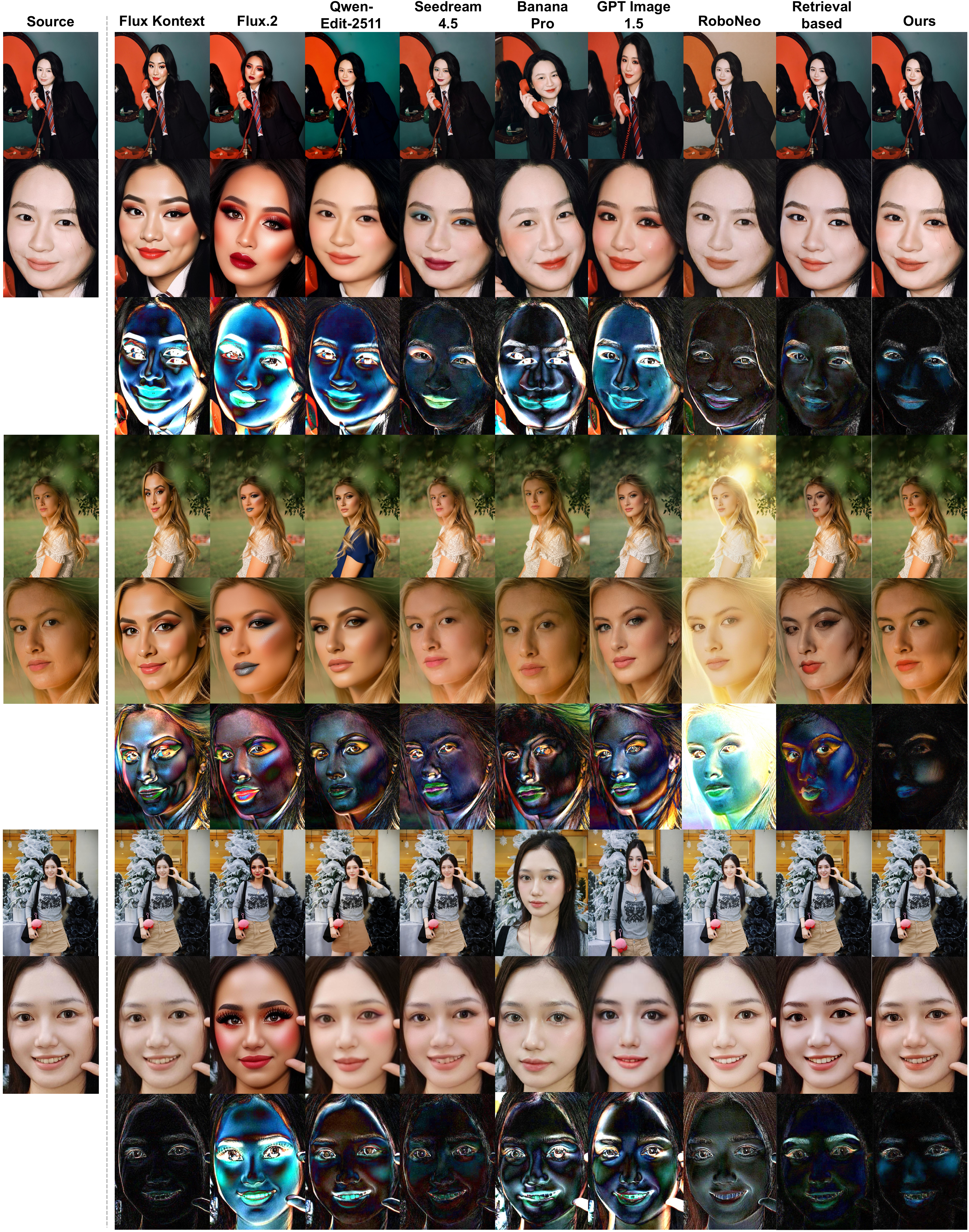}
    \caption{Additional qualitative comparisons. Each example shows the full portrait, facial close-up, and pixel-level difference map.}
    \label{fig:more_results_1}
\end{figure*}

\begin{figure*}[t]
    \centering
    \includegraphics[width=\linewidth]{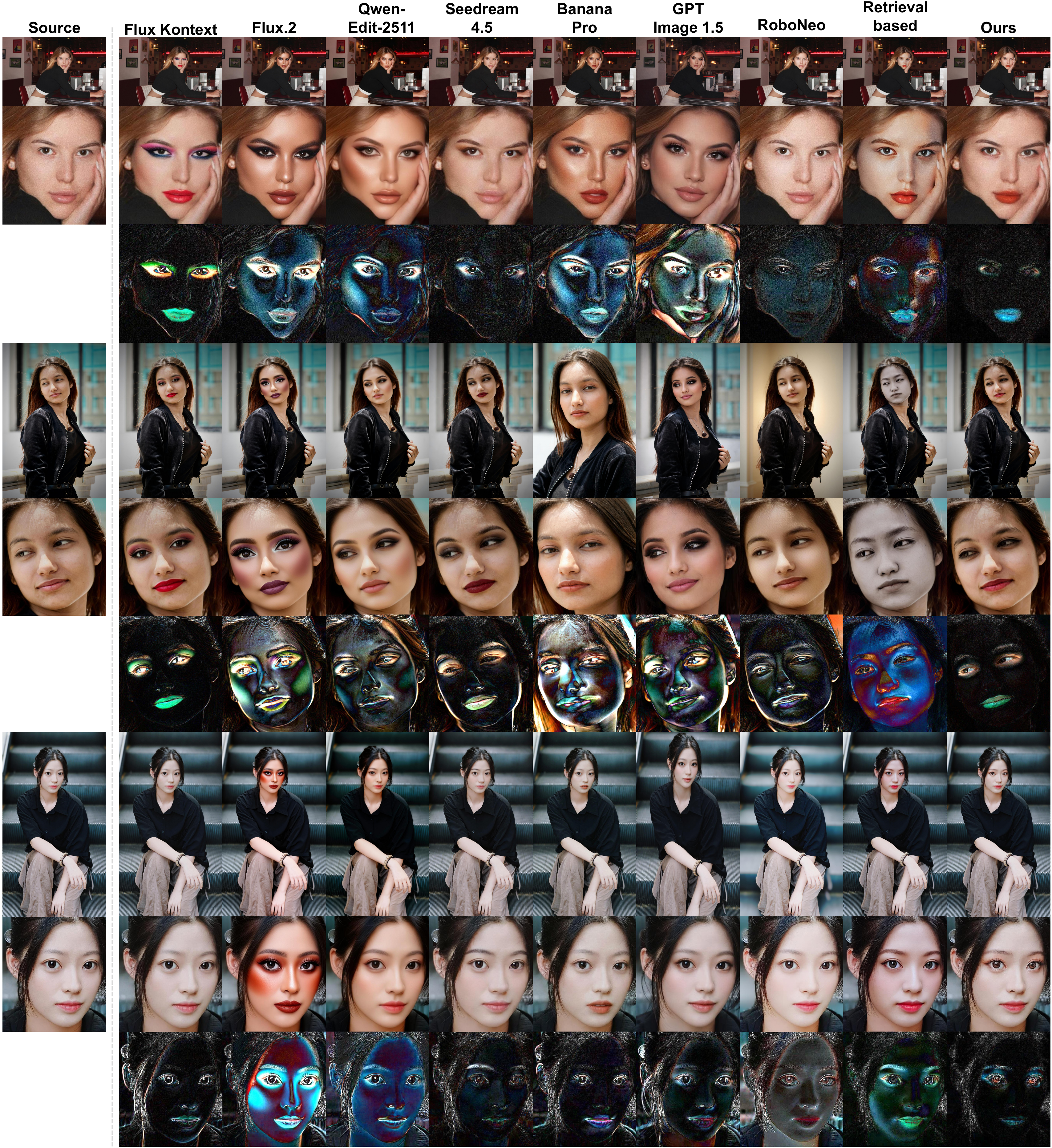}
    \caption{Additional qualitative comparisons. Each example shows the full portrait, facial close-up, and pixel-level difference map.}
    \label{fig:more_results_2}
\end{figure*}

\begin{figure*}[t]
    \centering
    \includegraphics[width=\linewidth]{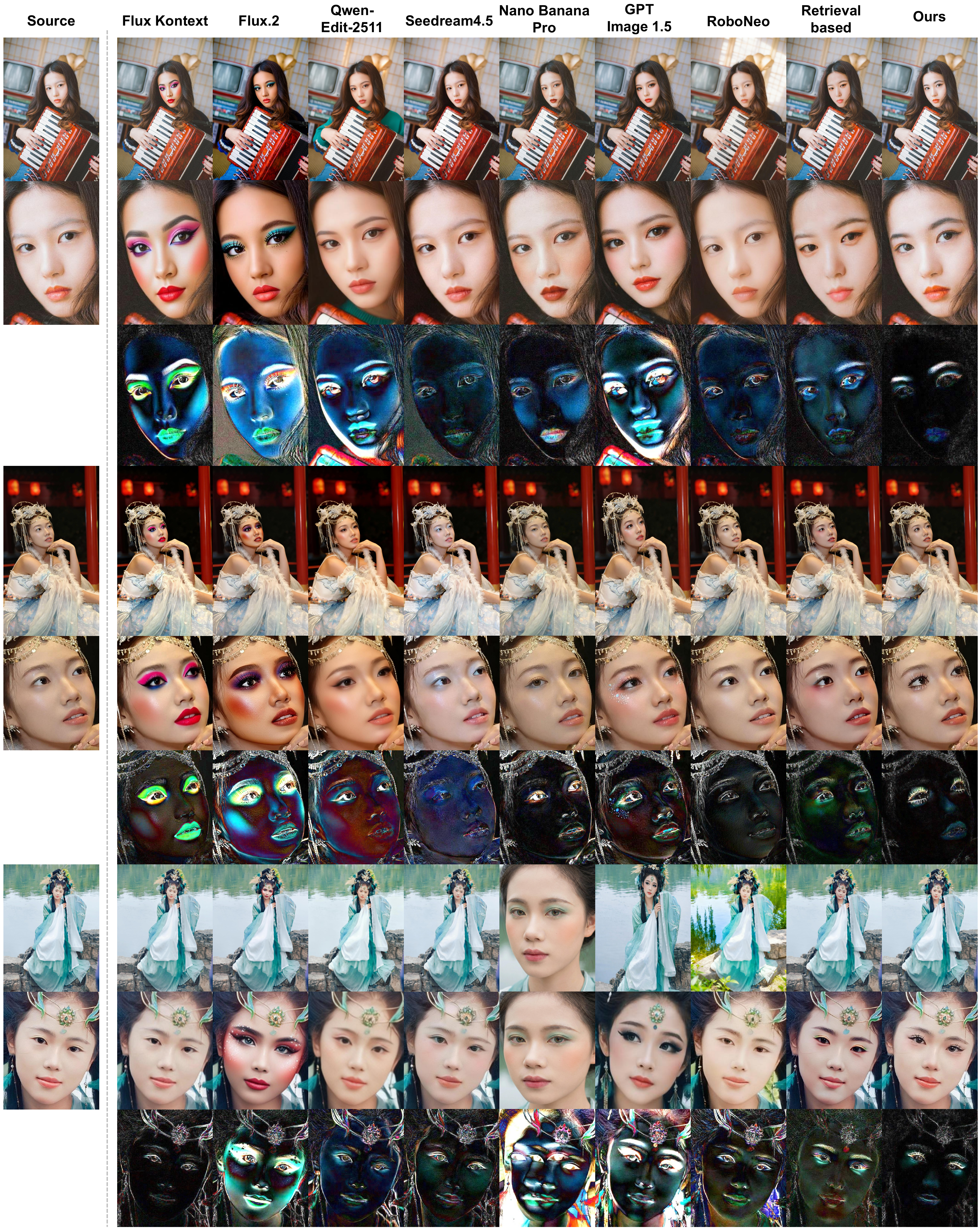}
    \caption{Additional qualitative comparisons. Each example shows the full portrait, facial close-up, and pixel-level difference map.}
    \label{fig:more_results_3}
\end{figure*}

\section{Limitations and Future Work}
\label{sec:limitations}

BRIM relies on semantic parsing and facial cropping, and segmentation errors around hair, accessories, or heavily occluded facial regions may result in inaccurate edit boundaries. The inverse de-makeup model used for offline training-pair construction may also retain residual cosmetics when processing extreme out-of-distribution styles, introducing imperfect supervision. Moreover, as the training data cannot exhaustively cover the long tail of cosmetic appearances, BRIM may generalize less reliably to rare or highly stylized makeup. VLM-based scores may also reflect evaluator-specific preferences and should therefore be interpreted together with objective metrics and human ratings. Future work may improve robustness to parsing and de-makeup errors, broaden the coverage of diverse cosmetic styles, and evaluate the method under a wider range of capture conditions.

\fi

\end{document}